\documentclass[11pt,a4paper]{article}

\usepackage[T1]{fontenc}
\usepackage[utf8]{inputenc}
\usepackage{lmodern}
\usepackage[margin=2.4cm]{geometry}
\usepackage{amsmath,amssymb}
\usepackage{graphicx}
\usepackage{booktabs}
\usepackage{tabularx}
\usepackage[table]{xcolor}
\usepackage{caption}
\usepackage[numbers,sort&compress]{natbib}
\usepackage{microtype}
\usepackage{enumitem}
\usepackage[hidelinks]{hyperref}
\usepackage[section]{placeins} 
\usepackage{flafter}           
\usepackage{float}             
\newcommand{\sout}[1]{\setbox0\hbox{#1}\rlap{\rule[0.6ex]{\wd0}{0.5pt}}\box0} 

\graphicspath{{figures/}}
\setlist{itemsep=2pt,topsep=4pt}

\definecolor{sigGreen}{HTML}{A9DBA5}   
\definecolor{weakGreen}{HTML}{E5F4E4}  
\definecolor{sigRed}{HTML}{F2A9A9}
\definecolor{weakRed}{HTML}{FBE3E3}

\title{Representing Unseen Tokens by Direct Weight Editing:\\
An LLM-Agent Study on Security-Patch Classifiers}
\author{
  Adam Mastalerz\\
  \small Silesian University of Technology, Gliwice, Poland
  \and
  Tomasz Skowron\\
  \small Silesian University of Technology, Gliwice, Poland
  \and
  Arkadiusz Czerwi\'nski\\
  \small Silesian University of Technology, Gliwice, Poland
  \and
  Adam Doma\'nski\\
  \small Silesian University of Technology, Gliwice, Poland
  \and
  Jakub Szygu{\l}a:\\
  \small Silesian University of Technology, Gliwice, Poland
}
\date{}

\begin{document}
\maketitle
\begin{abstract}
Weight-Space Programming (WSP)~\cite{takehi2026wsp} is a new method in which a large language model (LLM) reads the weights of a trained network and edits them directly, without gradients or a training loop. This study applies WSP to the input representation of text classifiers. The test case is the identification of silent security patches. Through the open framework Scalpel, an LLM agent (\textbf{claude-fable-5-2}) gets read and write access to the weights of 12 trained security-patch classifiers~\cite{skowron2027spi,wang2021patchrnn}. The agent gets no hint about possible defects. It analyses the models, finds a defect and repairs it by direct weight edits. The defect is in the input representation: in word-level embedding tables, the rows of tokens that do not occur in the training data keep their random initial values. Each edit is accepted only if a metric on separate data does not decrease. The final result is measured once, on a sealed test part. The repair increases F1 by up to 2.3 points. No gain is found for sub-word or pre-trained representations. In 50 newly trained Transformer models, F1 increases in all models by 0.93 points on average. Each doubling of the attention heads decreases the gain by 0.18 points. A fixed edit gives the same F1 as retraining with an UNK token, in milliseconds on a CPU. Thus WSP can repair trained networks without retraining. However, the input representation and the attention architecture set the limit of the repair.
\end{abstract}


\section{Introduction}
Trained neural networks often contain defects. The usual repair is retraining, which needs data, compute and time. A new method, Weight-Space Programming (WSP)~\cite{takehi2026wsp}, gives another way. In WSP, a large language model (LLM) reads the weights of a trained network and edits them directly. No gradients and no training loop are used. Thus the LLM can find a defect and repair it without retraining. WSP is very new, and few controlled studies of it exist.

This study applies WSP to the input representation of text classifiers. The representation of the textual input has a large effect on the quality of a classifier~\cite{skowron2027spi}. But it is not known which part of the representation causes the errors, and whether this part can be repaired after training. The test case is the identification of silent security patches: security fixes that are committed without a note that a vulnerability is fixed~\cite{wang2021patchdb}. In earlier work~\cite{skowron2027spi}, twelve classifiers were trained for this task on PatchDB, to measure how the input representation affects quality. They include the PatchRNN LSTM baseline~\cite{wang2021patchrnn}, a CNN, word-level Transformers with 1 to 16 attention heads, Transformers on BERT and RoBERTa tokens, a hybrid model and a fine-tuned CodeBERT. These models are used here for three reasons. First, all of them use the same data and the same training setup, so a difference in the effect of an edit can be linked to the representation. Second, their earlier results are known and can be reproduced, so a gain from an edit can be checked against them. Third, the present study continues the earlier one: it examines which part of the representation causes the errors found there.

An LLM agent (\texttt{claude-fable-5-2}) gets read and write access to the weights of these twelve classifiers and read access to the diagnostic subset (30\% of the test set) of original data. The agent gets no hypothesis and no hint about possible defects. The agent analyses the classifiers, finds defects by itself and writes the repairs into the weights. Each edit is accepted only if a metric on a separate part of the data does not decrease. The final result is measured once, on a sealed test part that the agent cannot read.

The main defect that the agent found was in the input representation. In a word-level classifier, one embedding vector is learned for each token. A token that does not occur in the training data gets no gradient. Thus its vector keeps its random initial value, and this vector adds noise to the decision. The repair of these vectors increases F1 by up to 2.3 points. In 50 newly trained models, the repair increases F1 in every model. The share of random vectors in the input predicts how much F1 is lost. The attention architecture that reads the input sets how much of this loss the repair can recover.
\linebreak
\linebreak
The contributions of this study are:
\begin{itemize}
\item to the authors' knowledge, the first application of WSP to the input representation of text classifiers;
\item a representation defect found by the agent, and a proposed mechanism that explains why the attention architecture sets its effect;
\item a strict control of the results: a guard rule enforced in code, a sealed test part, frequency-matched placebo edits and a Holm correction over all comparisons;
\item Scalpel, one of the first open frameworks for WSP, which other researchers can use with their own models;
\item a training-free repair recipe that gives the same F1 as retraining with an UNK token;
\item improved models for the identification of silent security patches, made without retraining.
\end{itemize}

The rest of the article is organised as follows. Section~\ref{sec:related} gives related work. Section~\ref{sec:theory} explains the defects that the agent finds. Section~\ref{sec:method} describes the data, the models, the tool and the procedure. Section~\ref{sec:results} gives the results on the twelve models. Section~\ref{sec:controls} tests whether these results are real. Section~\ref{sec:heads} repeats the edit on 50 new models and examines why some models gain more. Section~\ref{sec:limits} shows the cases that an edit cannot repair.

\section{Related work}
\label{sec:related}

\paragraph{Weight-Space Programming.} WSP was introduced by Takehi et al.\ in November 2026~\cite{takehi2026wsp}. In WSP, a frontier LLM gets a goal in plain language and reads the weights of another network. The LLM works out the function of each part, and then repairs or writes the weights. Thus the weights are treated as a program that can be read and edited. The first examples were control policies, small game-playing networks and the reasoning loops of a small language model. Within weeks, WSP was applied to in-context learning in language models~\cite{skianis2026icl}, to vision classifiers~\cite{ropinski2026vision}, to the repair of vision-language models~\cite{aluguvelly2026vlm} and to the injection of backdoors~\cite{wang2026backdoors}. These studies are preprints, and their statistical control varies. Some of them use bootstrap intervals and paired tests~\cite{ropinski2026vision}. But none of the studies that were found reports a correction for multiple comparisons or placebo edits.

\paragraph{Model editing and LLM agents.} Model editing changes a trained model without full retraining. Earlier methods use gradient-based hyper-networks~\cite{decao2021editing,mitchell2022mend}, rank-one or multi-layer edits of the feed-forward weights~\cite{meng2022rome,meng2023memit}, or arithmetic on task vectors in weight space~\cite{ilharco2023task}. A survey is given in~\cite{yao2023editing}. LLM agents that reason and act through tools~\cite{yao2023react} are also used to inspect networks, for example in automated interpretability~\cite{rottshaham2024maia}. In all of this work, either a person gives the edit target, or the network is only inspected and not changed. In WSP, the LLM also finds what must be edited. Thus WSP is also a tool for the analysis of neural networks: a defect that the agent finds and repairs shows how the network uses its weights.

\paragraph{Unseen and under-trained tokens.} Word-level models learn one embedding vector for each token of a fixed vocabulary~\cite{mikolov2013distributed}. Sub-word and character n-gram models were designed to avoid unseen tokens~\cite{sennrich2016bpe,bojanowski2017fasttext}. Pre-trained encoders start from learned vectors~\cite{feng2020codebert}. Under-trained tokens were recently found even in large language models~\cite{land2024magikarp}. But it is not known how the noise of such tokens travels through a Transformer~\cite{vaswani2017attention}, and why some architectures are hurt more than others.

\paragraph{Security-patch identification.} The automatic identification of silent security patches is a standard task. Public datasets such as PatchDB~\cite{wang2021patchdb} and baseline models such as PatchRNN~\cite{wang2021patchrnn} are available. In earlier work~\cite{skowron2027spi}, twelve deep models were trained on PatchDB and compared. The aim was to measure how the representation of the textual input affects the quality of the classifier. The models were the PatchRNN LSTM baseline~\cite{hochreiter1997lstm}, a CNN~\cite{kim2014cnn}, word-level Transformer encoders with 1 to 16 attention heads, Transformers on BERT and RoBERTa tokens~\cite{devlin2019bert,liu2019roberta}, a hybrid model and a fine-tuned CodeBERT. The comparison showed that the representation has a large effect on quality. But it did not show which part of the representation causes the errors. The present study uses these twelve models.

\section{Background and theory}
\label{sec:theory}

This section explains the theory behind the defects that the agent finds during its sessions (Sections~\ref{sec:rounds} and~\ref{sec:results}). The agent does not get this explanation beforehand. The agent is also not told to examine the input representation: it can read all weight tensors of a model. The explanation is given here, before the method, so that the later sections can be read without forward references. Four topics are covered:
\begin{itemize}
\item why some embedding rows stay random (Section~\ref{sec:untrained});
\item why rare rows are also noisy (Section~\ref{sec:shrink});
\item how this noise reaches the decision of a Transformer (Section~\ref{sec:attn});
\item why all models prefer the security class (Section~\ref{sec:bias}).
\end{itemize}

\subsection{Untrained rows of an embedding table}
\label{sec:untrained}
In a word-level model, each token $t$ is mapped to one row $\mathbf{e}_t = E[t,:]$ of an embedding matrix $E\in\mathbb{R}^{V\times d}$. In the archive models, $E$ is initialised by the PyTorch default, $E[t,j]\sim\mathcal{N}(0,1)$~\cite{paszke2019pytorch}. The loss $L$ of a batch is calculated only from the rows of the tokens in that batch. Thus:
\begin{equation}
\frac{\partial L}{\partial \mathbf{e}_t} = \mathbf{0}\quad\text{if token } t \text{ does not occur in the batch.}
\end{equation}
With Adam and no weight decay, a row with a zero gradient in every step is never changed. Thus a token that is not in the training set keeps a random vector. The length (norm) of this vector is approximately $\sqrt{d}$ ($\approx 11.3$ for $d=128$). The vocabulary of the archive models also contains tokens that occur only outside the training set. Thus many test tokens have such random rows:
\begin{itemize}
\item 57\,\% of the test messages contain at least one of these tokens;
\item in M3, 18\,\% of all message words have random vectors.
\end{itemize}

A random row does not simply hold no information. It holds wrong information that points in a random direction. Its effect on the output is a random shift of the decision margin $m(x) = z_1(x) - z_0(x)$, where $z_c$ are the logits. The model predicts a security patch when $m(x)>0$. If the row is set to zero (the \emph{zero edit}), the token becomes neutral, and the random shift is removed. Another option is to fill the row with the mean of the trained rows. In the models of this study, both options give the same F1, within 0.05 points. The reason: trained rows have approximately the same norm as untrained rows, because training moves the message embeddings only a little from their random start.

\subsection{Shrinkage by training count}
\label{sec:shrink}
A row of a token that occurs in only one or two training patches is still mostly random. A simple model explains this. Each row is the sum of a true direction $\boldsymbol{\mu}_t$ and noise. Training removes more noise when more training patches contain the token. This number of patches is $c_t$. With a normal prior $\boldsymbol{\mu}_t\sim\mathcal{N}(\mathbf{0},\tau^2 I)$ and $c_t$ noisy observations of variance $\sigma^2$, the best estimate (the posterior mean) is the observed mean multiplied by
\begin{equation}
a_t = \frac{c_t}{c_t + k},\qquad k = \sigma^2/\tau^2 .
\end{equation}
Round 3 uses this factor as a recipe: every row is multiplied by $c_t/(c_t+k)$, with one fixed $k$. The result:
\begin{itemize}
\item untrained rows ($c_t=0$) become zero;
\item rare rows become shorter;
\item frequent rows stay almost the same.
\end{itemize}
This argument is a heuristic, not a proof. The value of $k$ is selected on data (Section~\ref{sec:rounds}).

\subsection{How the noise reaches the decision}
\label{sec:attn}
In the Transformer models, the message feature is the encoder output at a class token. In one head, the class token gives an attention weight to each token $j$:
\begin{equation}
\alpha_j = \frac{\exp(\mathbf{q}^\top \mathbf{k}_j/\sqrt{d_h})}{\sum_i \exp(\mathbf{q}^\top \mathbf{k}_i/\sqrt{d_h})},\qquad \mathbf{k}_j = W_K\mathbf{x}_j .
\end{equation}
The head output is $\sum_j \alpha_j W_V \mathbf{x}_j$~\cite{vaswani2017attention}. A random row $\mathbf{x}_u$ can reach the output through two paths:
\begin{enumerate}
\item \emph{Direct path.} The term $\alpha_u W_V\mathbf{x}_u$ is added to the output.
\item \emph{Attention path.} The score $\mathbf{q}^\top W_K\mathbf{x}_u$ changes. Thus all weights $\alpha_j$ move, and the head reads a different amount of the clean signal.
\end{enumerate}
The second path depends on how sharp the attention is. With a sharp softmax, a small change of one score causes a large change of the weights.

With $H$ heads, each head has its own $W_K^{(h)}$ and $W_V^{(h)}$. Thus the same random row gives a different disturbance to each head. If these disturbances have a low correlation, their sum grows more slowly than the signal that all heads share. The noise-to-signal ratio then falls approximately as $1/\sqrt{H}$. This simple model gives a prediction: untrained rows affect models with few heads most, so these models gain most from the zero edit. Section~\ref{sec:heads} tests this prediction on 50 models. Earlier work found that many heads of a trained Transformer are redundant~\cite{michel2019sixteen}. The present result suggests one possible reason why this redundancy is useful: it may protect the model against input noise.

\subsection{Class weights and the output bias}
\label{sec:bias}
The archive models were trained with a class-weighted cross-entropy $L = -\sum_n w_{y_n}\log p_\theta(y_n\mid x_n)$. The weights are inversely proportional to the class counts. The training set has 9,991 security and 20,442 non-security patches, so $w_1 = 0.6717$ and $w_0 = 0.3283$. This loss has its minimum when $p_\theta(y\mid x)\propto w_y\,p(y\mid x)$. Thus the learned margin is
\begin{equation}
m(x) = \log\frac{p(1\mid x)}{p(0\mid x)} + \ln\frac{w_1}{w_0},\qquad \ln\frac{w_1}{w_0} = \ln\frac{20{,}442}{9{,}991} = 0.716 .
\end{equation}
Because of this constant, every model prefers the security class. Subtraction of 0.716 from the output bias of the security class removes the constant. This is the logit adjustment of~\cite{menon2021logit}, and a special case of the prior correction of~\cite{saerens2002adjusting}. After this correction, the model is calibrated for accuracy, but not for F1. For a calibrated classifier, the threshold that gives the best F1 is below 0.5~\cite{lipton2014f1}. Thus a preference for the positive class helps F1. Rounds 1 and 2 show both sides of this effect.

\section{Materials and methods}
\label{sec:method}

The study had four steps:
\begin{enumerate}
\item The twelve trained models of the earlier study and their test data are loaded. The test set is divided into three parts (Section~\ref{sec:data}).
\item An LLM agent edits the weights of each model through the Scalpel tool, in three rounds (Sections~\ref{sec:tool} and~\ref{sec:rounds}).
\item Additional control tests are conducted on the same models to check whether the gains are real (Section~\ref{sec:controls}).
\item 50 new Transformers are trained to further investigate whether the pattern suggested by the agent's edits is real: 10 architectures, 5 random seeds each. The edit and the mechanism are tested on them (Section~\ref{sec:heads}). Transformers are used because, in step 2, the gain differs most between the Transformer architectures.
\end{enumerate}

\subsection{Data and models}
\label{sec:data}
All models come from the earlier study~\cite{skowron2027spi} were trained on PatchDB~\cite{wang2021patchdb}, with the preprocessing of PatchRNN~\cite{wang2021patchrnn}: 35,576 code tokens and 80,831 message tokens. Each model reads a commit: the code before the change, the code after the change and the commit message. Each model gives two logits: security patch or not. All models use the same training set of 30,433 patches.

The original test set has 7,608 commits (split seed 10). It is divided once, with a fixed seed, into three parts (Table~\ref{tab:parts}). Each part has one role:
\begin{itemize}
\item The \emph{diagnostic part} (\emph{diag}) is the only data that the agent can read: the samples, their labels and the model outputs. The agent uses it to find defects.
\item The \emph{guardian part} (\emph{guard}) has the role of a validation set. The agent cannot read its samples. The tool calculates only one number on it, the guard metric. This number decides whether an edit is accepted (Section~\ref{sec:tool}).
\item The \emph{holdout part} (\emph{hold/holdout}) is the final test (sub)set. It is sealed: neither the agent nor the tool reads it during a session. It is read once, at the end of a session, and the final result is measured on it.
\end{itemize}

\begin{table}[!htbp]
\centering
\caption{Parts of the test set.}
\label{tab:parts}
\small
\begin{tabular}{lrl}
\toprule
Part & Patches & Role \\
\midrule
diagnostic (diag) & 2,282 & The agent reads samples, labels and model outputs. \\
guardian (guard) & 1,522 & Validation; only the guard metric is calculated. \\
holdout (hold) & 3,804 & Test; sealed, read once at the end of a session. \\
\bottomrule
\end{tabular}
\end{table}

Table~\ref{tab:models} lists the twelve models. They differ mainly in how the input text is represented:
\begin{itemize}
\item word-level tables trained from zero (M0 to M5, M8, M12, M13);
\item sub-word tokens (M6, M7);
\item a hybrid of three word-level models (M14);
\item a pre-trained encoder (M15).
\end{itemize}
Model~1 of the archive cannot be rebuilt, so it is not used. For ten models, the archive predictions are reproduced exactly (one sample differs for M0). For M14 and M15, the published test accuracy is reproduced within 0.04 points.

\begin{table}[!hbp]
\centering
\caption{The twelve archive models~\cite{skowron2027spi}. F1, precision and recall in \%, MCC as a fraction, on the holdout part with the original weights.}
\label{tab:models}
\small
\begin{tabularx}{\linewidth}{llXrrrr}
\toprule
ID & Name & Input representation and architecture & F1 & MCC & Prec. & Rec. \\
\midrule
M0 & LSTM & word-level tables, bidirectional LSTM (PatchRNN baseline) & 73.7 & 0.612 & 74.1 & 73.4 \\
M2 & CNN & word-level tables, 2-D convolutions & 73.3 & 0.618 & 77.7 & 69.4 \\
M3 & Trans-1H & word-level tables, Transformer encoder, 1 head, 1 layer & 72.7 & 0.589 & 70.0 & 75.5 \\
M4 & Trans-2H & word-level tables, Transformer encoder, 2 heads & 71.6 & 0.574 & 69.5 & 73.8 \\
M5 & Trans-8H & word-level tables, Transformer encoder, 8 heads & 74.0 & 0.604 & 67.9 & 81.4 \\
M6 & Trans-8H+BERT & BERT word pieces, Transformer encoder, 8 heads & 65.1 & 0.469 & 61.0 & 69.9 \\
M7 & Trans-8H+RoBERTa & RoBERTa byte-pair tokens, Transformer encoder, 8 heads & 68.4 & 0.528 & 67.1 & 69.8 \\
M8 & Trans-16H & word-level tables, Transformer encoder, 16 heads & 71.8 & 0.579 & 70.8 & 72.8 \\
M12 & Trans-8H-2E & word-level tables, Transformer encoder, 2 encoder layers & 74.5 & 0.613 & 69.2 & 80.8 \\
M13 & Trans-1H-2E & word-level tables, Transformer encoder, 2 encoder layers & 72.8 & 0.588 & 68.7 & 77.6 \\
M14 & Hybrid & dense head over the features of M0, M2 and M5 & 76.6 & 0.655 & 77.4 & 75.8 \\
M15 & CodeBERT & pre-trained RoBERTa-base encoder, fine-tuned & 85.2 & 0.780 & 84.2 & 86.3 \\
\bottomrule
\end{tabularx}
\end{table}

\subsection{The tool and the agent loop}
\label{sec:tool}
\begin{figure}[!htbp]
\centering
\includegraphics[width=\linewidth]{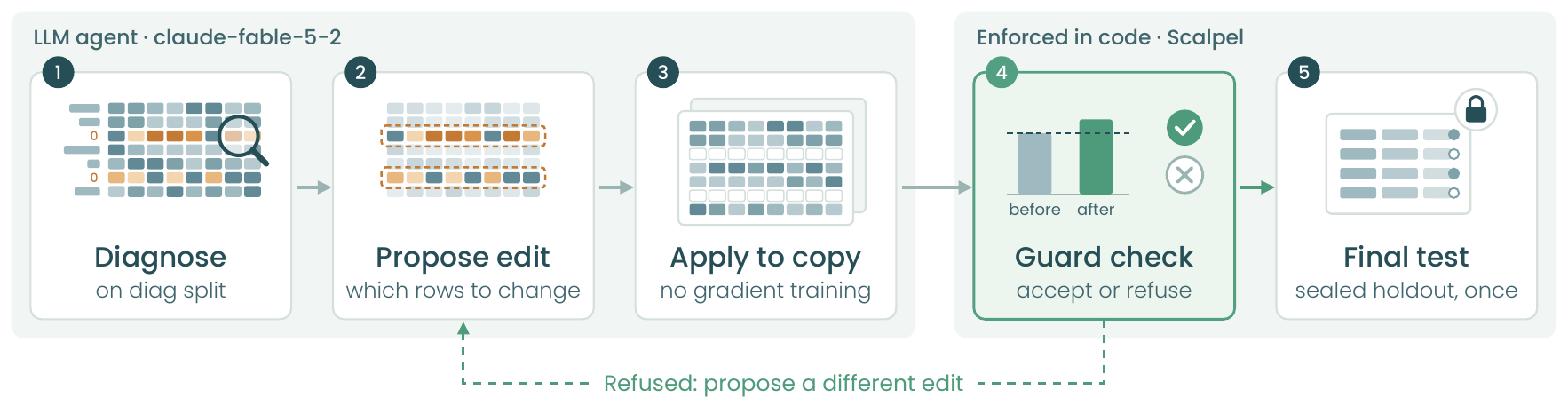}
\caption{One agent session. Steps 1 to 3 are done by the LLM agent: a defect is diagnosed on the diagnostic part, an edit is proposed, and the edit is applied to a copy of the weights. Steps 4 and 5 are enforced in code by Scalpel: the edit is accepted only if the guard metric does not decrease, and the sealed holdout part is read once, at the end of the session. If an edit is refused, the agent proposes a different edit.}
\label{fig:loop}
\end{figure}

Scalpel loads a trained model and splits its forward pass into cached stages (code before, code after, message, head). The agent gets tool calls to read samples, run diagnostics, edit tensors, evaluate and commit. The agent works in sessions, with one model per session (Figure~\ref{fig:loop}). In each session:
\begin{enumerate}
\item the agent searches for a defect on the diagnostic part;
\item the agent writes an edit to a copy of the weights;
\item the tool keeps the edit only if the edit passes the guard check.
\end{enumerate}

The guard check follows a fixed rule, the \emph{guard rule}:
\begin{enumerate}
\item The agent proposes an edit.
\item The tool applies the edit to a copy of the weights. Then the tool calculates the guard metric on the guard part.
\item If the guard metric is lower than before the edit, the tool refuses the edit. Otherwise, the agent can commit the edit.
\end{enumerate}
The guard rule is enforced in code. Thus, the agent cannot skip it. The holdout part is opened once, at the end of a session.

The guard metric is set by the authors, not by the agent. In round 1, the guard metric was MCC. Round 1 showed that an edit can increase MCC but at the same time noticeably decrease F1 (Section~\ref{sec:rounds}). While MCC has advantages over F1-score in many binary classification problems \cite{chicco2020mcc}, F1-score remains the most common metric. Thus, for rounds 2 and 3, the authors changed the guard metric to F1.

Everything else is done by the agent. The agent gets no hint about what to look for, and it is not told to examine the input representation. The agent finds the defects from the weights and from the model outputs on the diagnostic part: untrained embedding rows, the class-weight constant in the output bias, unused branches and dead LSTM states. The agent also finds the rules that repair them. All weight edits are made by \texttt{claude-fable-5-2}. A sub-agent with \texttt{claude-sonnet-5-5} runs the control tests.

\begin{figure}[!htbp]
\centering
\includegraphics[width=0.8\linewidth]{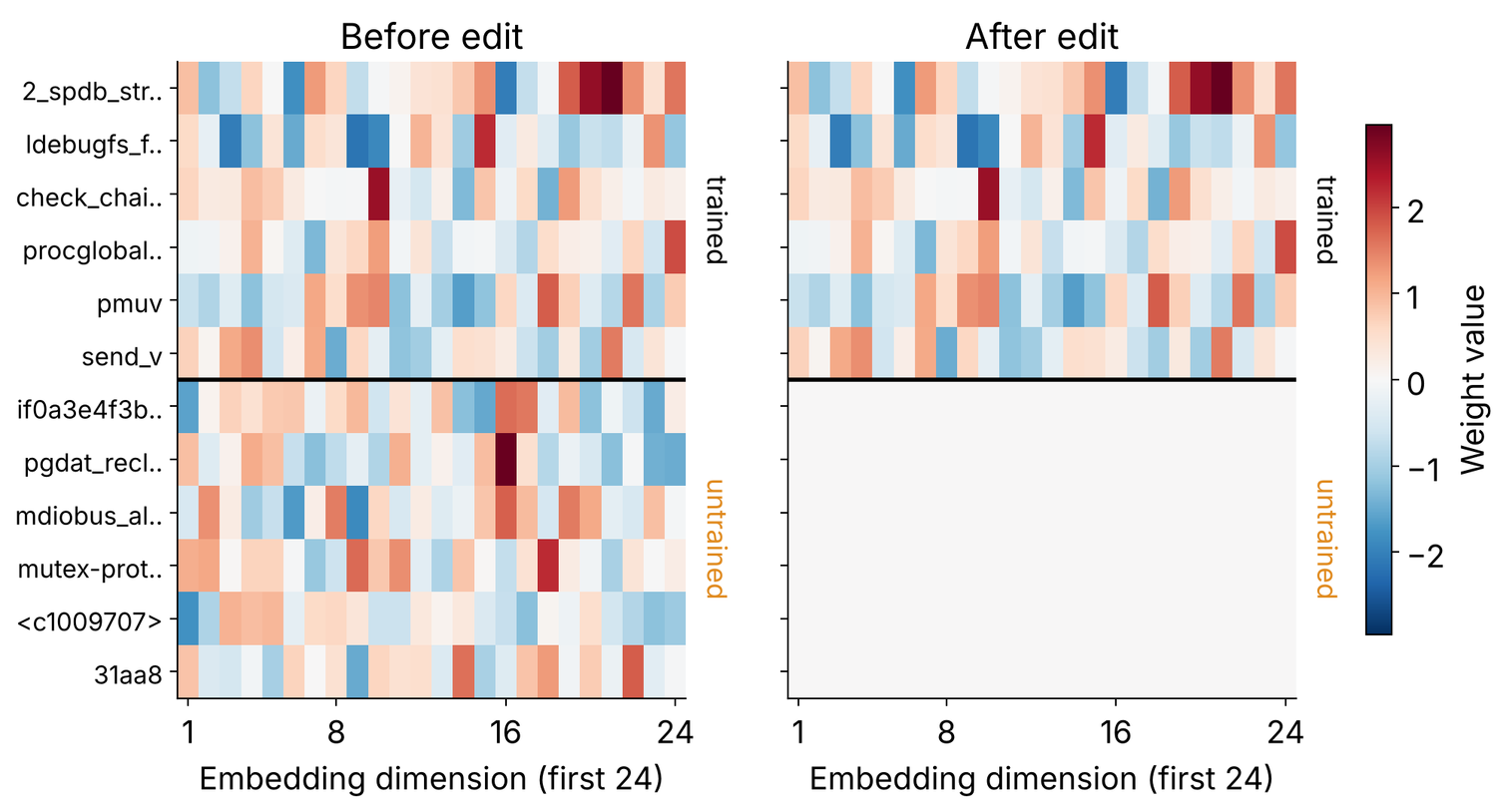}
\caption{The zero edit on part of the message table of M3. Trained rows stay. Untrained rows become zero.}
\label{fig:zero}
\end{figure}

\pagebreak

\subsection{Three rounds}
\label{sec:rounds}
\begin{figure}[!htbp]
\centering
\includegraphics[width=\linewidth]{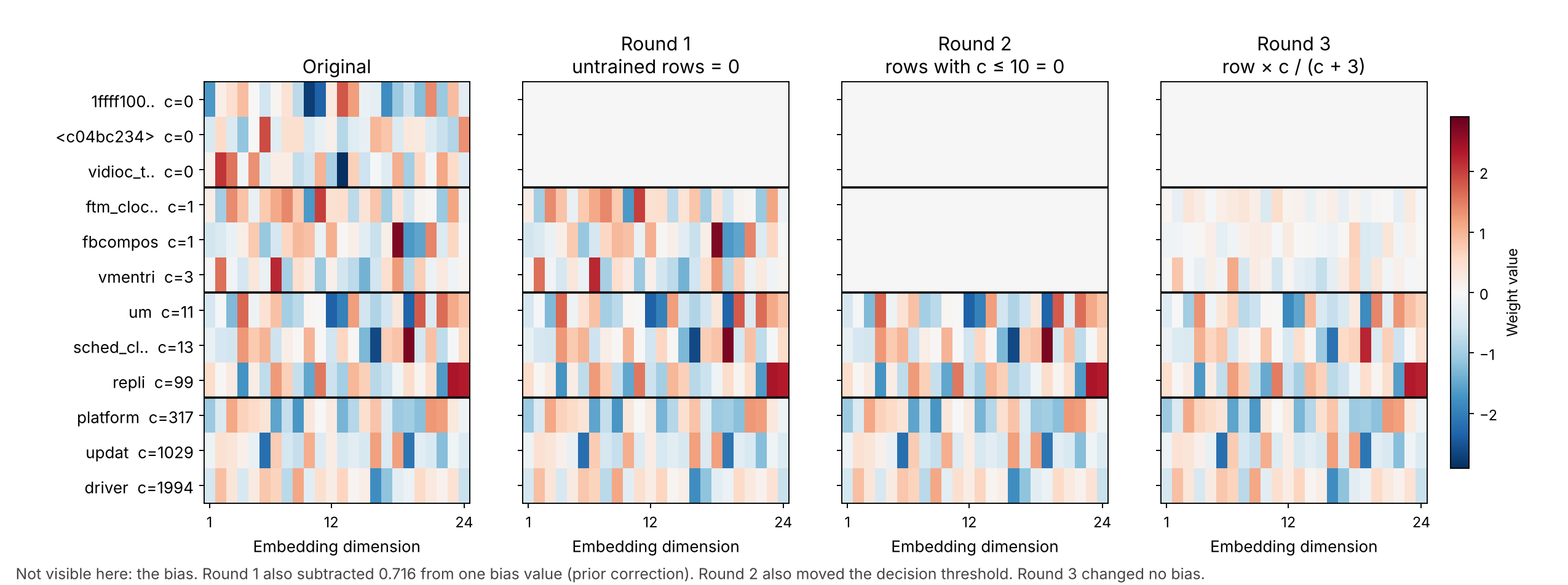}
\caption{What each round changes in the message table of M3, rows sorted by training count $c$. Round 1 zeroes only rows with $c=0$, round 2 also rare rows ($c\le 10$), round 3 shrinks every row by $c/(c+3)$.}
\label{fig:rounds}
\end{figure}

The sessions are done in three rounds. Each round starts again from the original weights. The agent proposes the edit rules of all rounds, after it reads the weight tensors and compares them with the training counts of the tokens. Only the guard metric is set by the authors (Section~\ref{sec:tool}).
\begin{description}[leftmargin=0pt,style=unboxed]
\item[Round 1: zero the untrained rows and correct the output bias (guard: MCC).] The agent sets the untrained rows to zero (Figure~\ref{fig:zero}). The agent also finds a second defect: all models prefer the security class, because they were trained with class weights (Section~\ref{sec:bias}). To remove this preference, the agent subtracts 0.716 from the output bias of the security class. This correction increases accuracy and MCC. But recall decreases, so F1 does not increase, and in some models it decreases (Section~\ref{sec:results}).
\item[Round 2: zero the untrained rows only (guard: F1).] Round 1 shows that, for F1, the preference for the security class is not a defect: a lower threshold gives a higher F1 (Section~\ref{sec:bias}). Thus, in round 2, the output bias is not corrected. The agent sets the untrained rows to zero. For M3, the agent also sets to zero the rows of tokens that occur in 10 or fewer training patches. Then the agent tries small shifts of the output bias on the diagnostic part. For five models, a shift gives a higher F1, and the shift is applied (M0 $+1.1$, M2 $+0.1$, M3 $+0.2$, M5 $-0.7$, M15 $-1.5$).
\item[Round 3: shrink every row by its training count (guard: F1).] The agent makes the finding about untrained rows into one fixed recipe: every row is multiplied by $c/(c+3)$ (Section~\ref{sec:shrink}). Untrained rows become zero, rare rows become shorter, and frequent rows stay almost the same. The agent selects this recipe on the diagnostic part from 22 candidates: replacement by the padding row, and shrinkage towards zero or towards the padding row with $k\in\{1,3,10,30,100\}$, each with and without a bias shift. The recipe is fixed for all models before the test. The recipe changes no bias. It is applied to a model only if guard F1 does not decrease.
\end{description}
Figure~\ref{fig:rounds} shows the effect of each round on the message table of M3. Table~\ref{tab:defects} lists all defects that the agent finds.

\begin{table}[!htbp]
\centering
\caption{Defects found by the agent, the direct edit for each, and the effect on the holdout part.}
\label{tab:defects}
\small
\begin{tabularx}{\linewidth}{>{\raggedright\arraybackslash}X>{\raggedright\arraybackslash}X>{\raggedright\arraybackslash}X}
\toprule
Defect & Direct edit & Effect on the holdout part \\
\midrule
Class weights of the loss stay in the output bias: too many false positives & Subtract $\ln(20{,}442/9{,}991)=0.716$ from one bias value & Accuracy $+1.3$ to $+2.6$ points in 7 Transformers; recall $-5$ to $-18$ points; F1 flat or lower (M7 $-2.0$, M6 $-4.3$) \\
Message embedding rows never changed by training & Zero in these rows, then a bias shift that keeps the mean margin & F1 up in M3, M4 and M8; accepted in 10 models \\
Rows of rare tokens (count $\le 10$) add noise & Zero in these rows & Accepted in round 2 for M3 only \\
Decision threshold not at the F1 optimum & Bias shift found on diag & Accepted for 5 models; no significant effect alone \\
Code branches that the decision does not use & Gain zero on the code features & No gain; the word-level models are commit-message classifiers \\
Dead forward LSTM states, 2 to 18 unused tensors & None & Diagnostic only \\
\bottomrule
\end{tabularx}
\end{table}

\subsection{Metrics and statistics}
\label{sec:stats}
All later sections use the same metrics and tests. The main metric is F1 of the security class, as in the earlier study. MCC is also reported, because it uses all four cells of the confusion matrix and is less affected by class imbalance~\cite{chicco2020mcc}. Each change against the original weights is tested with a two-sided paired bootstrap over patches (10,000 resamples)~\cite{efron1993bootstrap}. Many comparisons are made, so the $p$-values are corrected with the Holm procedure~\cite{holm1979simple}. A result is called significant if $p_{\mathrm{Holm}}<0.05$.

\subsection{Control tests and replication}
The gains of the agent edits (Section~\ref{sec:rounds}) are checked in two ways. First, control tests are run on the eight word-level archive models: placebo edits, simpler fixes and a fill of the untrained rows with the mean trained row (Section~\ref{sec:controls}). Second, 50 new Transformers are trained. They have 1, 2, 4, 8 or 16 heads and one or two encoder layers. This gives $5\times 2 = 10$ architectures. Each architecture is trained with 5 seeds, so there are 50 models. On these models, the zero edit and the round 3 recipe are applied without change. The result is compared with retraining on an UNK token. Intervention tests on the attention examine the mechanism (Section~\ref{sec:heads}).

\pagebreak
\section{Results on the twelve archive models}
\label{sec:results}

\begin{figure}[!htbp]
\centering
\includegraphics[width=0.8\linewidth]{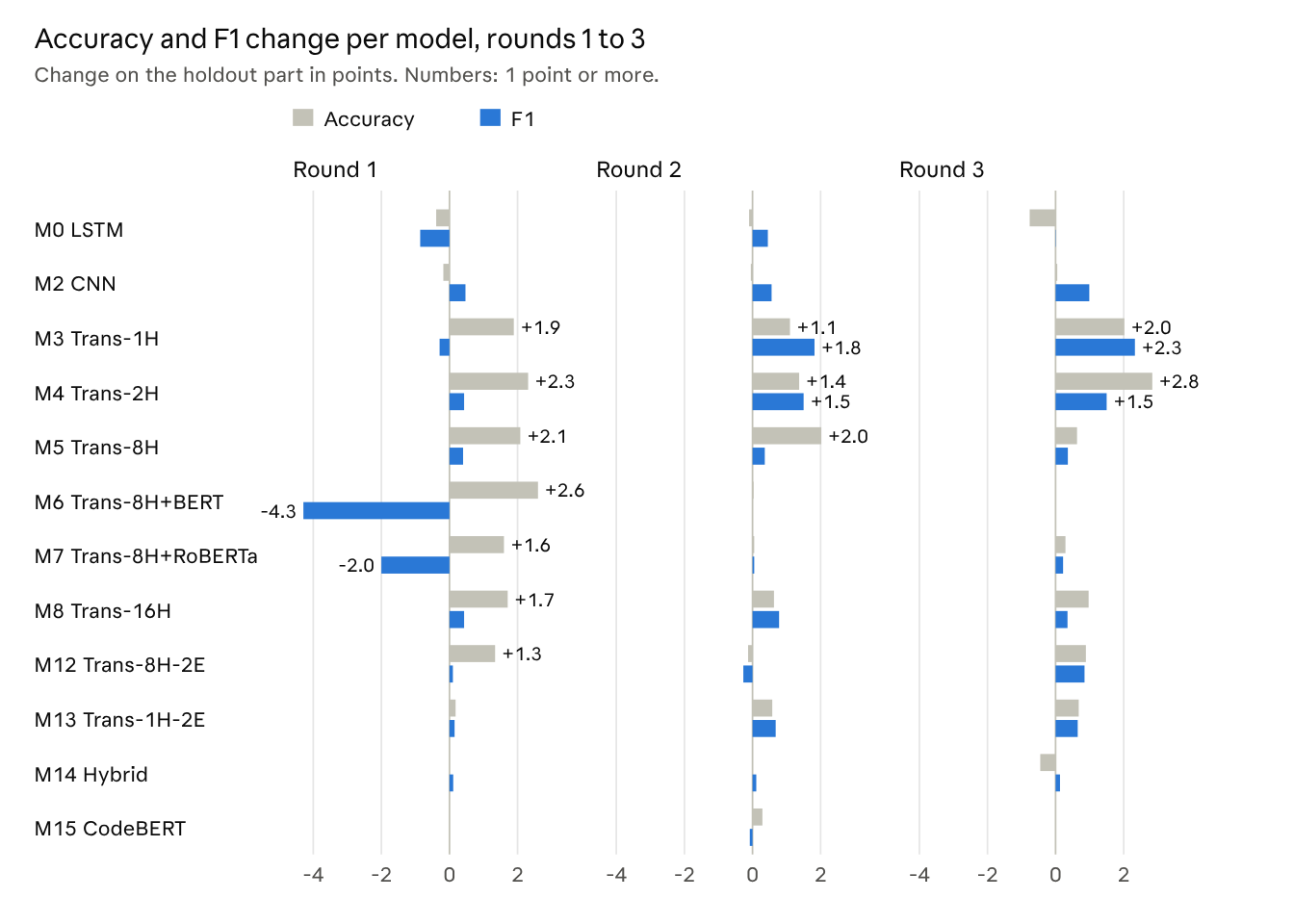}
\caption{Change of accuracy (grey) and F1 (blue) of each model after each round, in points, on the holdout part.}
\label{fig:accf1}
\end{figure}

\begin{figure}[p]
\centering
\includegraphics[width=0.92\linewidth]{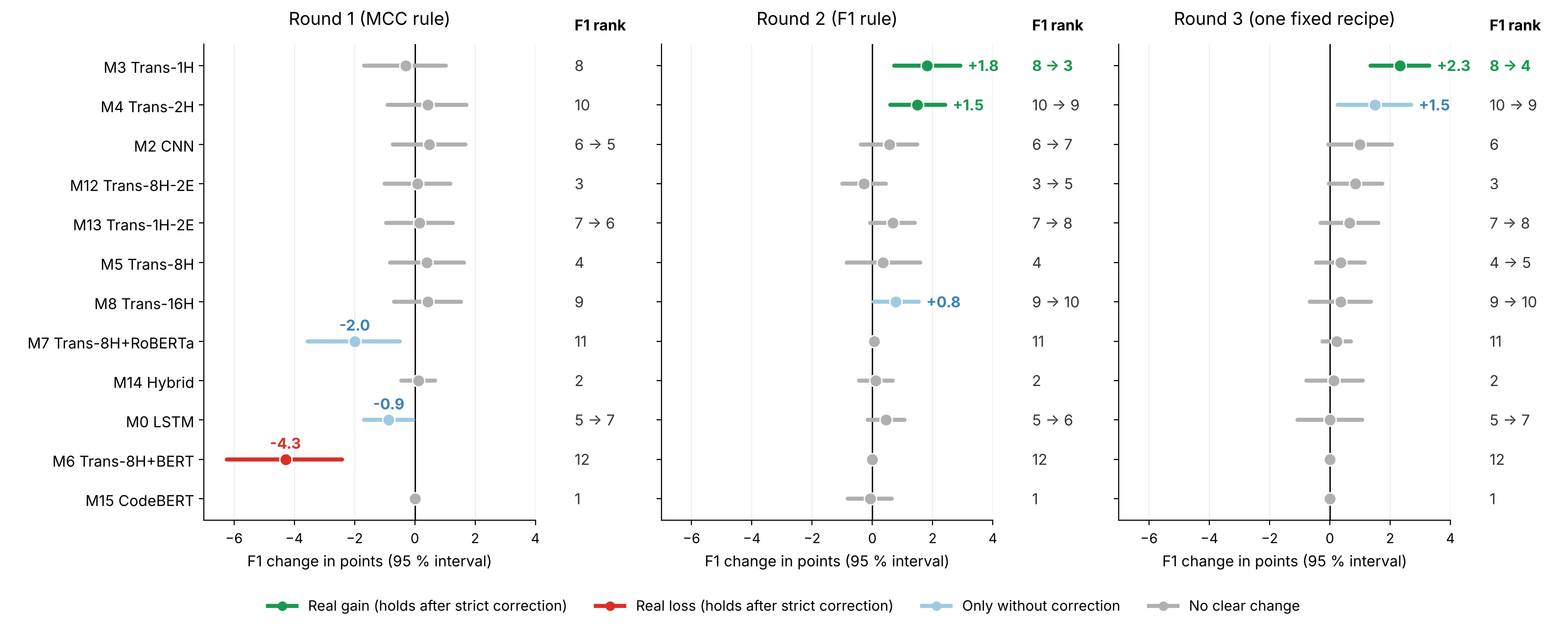}
\caption{F1 change per model with 95\,\% intervals for rounds 1, 2 and 3. Green and red: significant after the Holm correction over 36 tests; light blue: significant only without it; grey: noise. The columns give the F1 rank with the original weights and after each round.}
\label{fig:forest}
\vspace{8pt}
\includegraphics[width=0.88\linewidth]{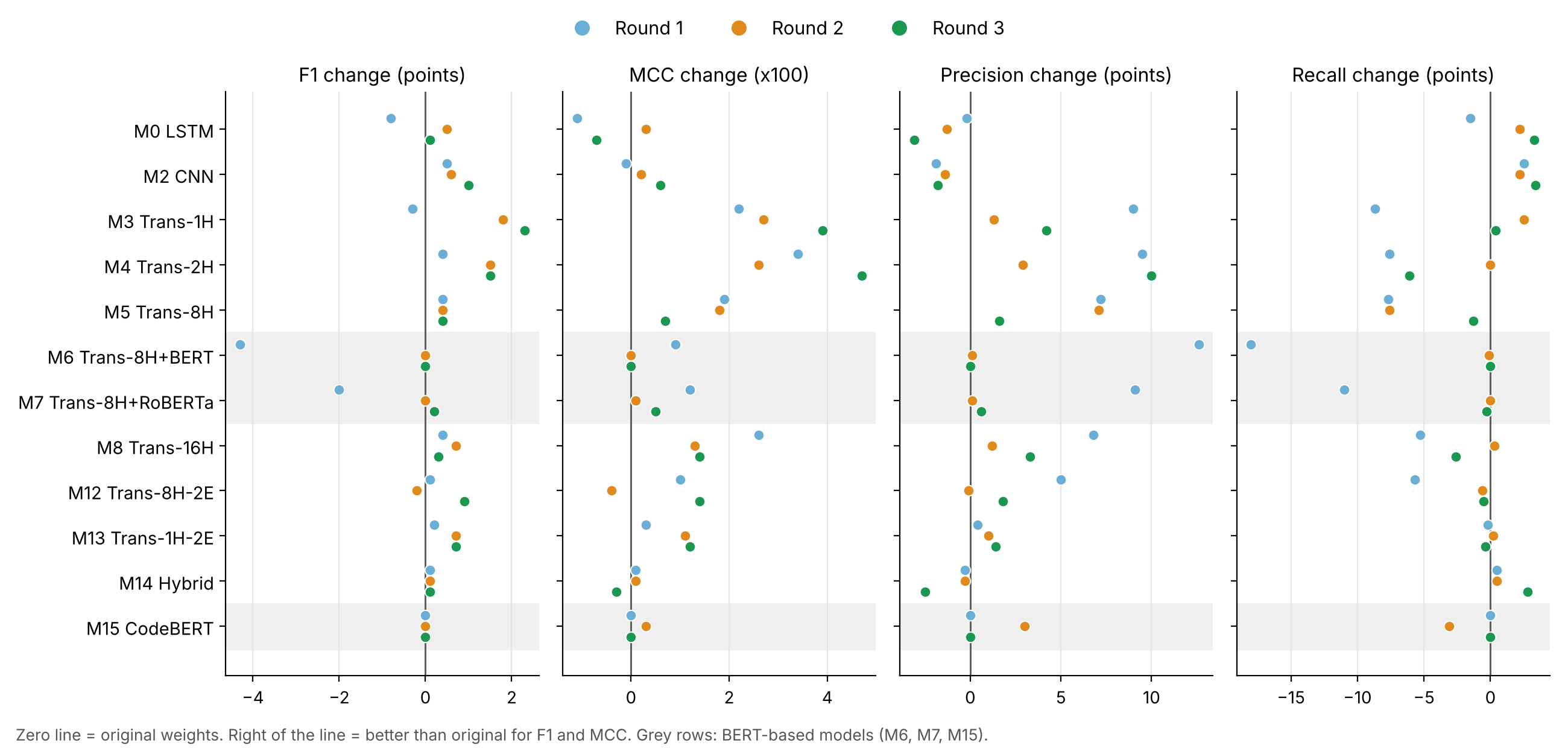}
\caption{Change of F1, MCC, precision and recall after rounds 1, 2 and 3, against the original weights (zero line). For F1 and MCC, a dot to the right of the line is a gain. Grey rows are the BERT-based models (M6, M7, M15).}
\label{fig:metrics}
\end{figure}

This section gives the effect of the three rounds on the holdout part, that is, on the sealed test part (Section~\ref{sec:data}). Figure~\ref{fig:accf1} shows the change of accuracy and F1. Figure~\ref{fig:forest} shows the F1 change with its 95\,\% interval. Table~\ref{tab:all} gives all metrics.

The rows of Table~\ref{tab:all} are coloured by the F1 test only. A green or red row is a significant F1 gain or loss after the Holm correction over 36 tests (12 models, 3 rounds). A pale row is significant only before the correction ($p<0.05$). Two rows are struck out. In these rows, round 3 is not applied, so the values are those of the original weights. For M6, the tool refuses the edit, because guard F1 decreases. For M15, the embeddings were pre-trained on a large corpus. Thus the training counts in PatchDB do not show how well a row is trained.

The main observations are:
\begin{itemize}
\item The bias correction of round 1 increases accuracy by 1.3 to 2.6 points. But recall decreases. Thus F1 stays the same in most models and decreases in M6 and M7. M6 loses 4.3 points.
\item Round 3 gives the largest gain: M3 increases by 2.3 points and moves from rank 8 to rank 4 of the twelve models. M4 increases by 1.5 points in rounds 2 and 3.
\item After the Holm correction over all 36 comparisons, four results stay significant: the gains of M3 in round 2 ($+1.82$) and round 3 ($+2.33$), the gain of M4 in round 2 ($+1.50$), and the round 1 loss of M6 ($-4.29$). All other changes are within noise.
\end{itemize}

\begin{table}[!htbp]
\centering
\caption{All metrics after each round on the holdout part (3,804 patches). F1, precision and recall in \%, MCC as a fraction. $p_{\mathrm{Holm}}$: paired bootstrap test of the F1 change against the original weights, Holm-corrected over 36 tests. Values below 0.001 are at the resolution limit of the bootstrap. Colours and struck-out rows are explained in the text.}
\label{tab:all}
\footnotesize
\renewcommand{\arraystretch}{0.92}
\begin{tabular}{llrrrrr}
\toprule
Model & State & F1 & MCC & Precision & Recall & $p_{\mathrm{Holm}}$ \\
\midrule
M0 LSTM & Original & 73.7 & 0.612 & 74.1 & 73.4 & -- \\
\rowcolor{weakRed} & Round 1 & 72.9 & 0.601 & 73.9 & 71.9 & 1.00 \\
 & Round 2 & 74.2 & 0.615 & 72.8 & 75.6 & 1.00 \\
 & Round 3 & 73.8 & 0.605 & 71.0 & 76.7 & 1.00 \\
\midrule
M2 CNN & Original & 73.3 & 0.618 & 77.7 & 69.4 & -- \\
 & Round 1 & 73.8 & 0.617 & 75.8 & 71.9 & 1.00 \\
 & Round 2 & 73.9 & 0.620 & 76.3 & 71.6 & 1.00 \\
 & Round 3 & 74.3 & 0.624 & 75.9 & 72.8 & 1.00 \\
\midrule
M3 Trans-1H & Original & 72.7 & 0.589 & 70.0 & 75.5 & -- \\
 & Round 1 & 72.4 & 0.611 & 79.0 & 66.8 & 1.00 \\
\rowcolor{sigGreen} & Round 2 & 74.5 & 0.616 & 71.3 & 78.0 & 0.03 \\
\rowcolor{sigGreen} & Round 3 & 75.0 & 0.628 & 74.2 & 75.9 & 0.007 \\
\midrule
M4 Trans-2H & Original & 71.6 & 0.574 & 69.5 & 73.8 & -- \\
 & Round 1 & 72.0 & 0.608 & 79.0 & 66.2 & 1.00 \\
\rowcolor{sigGreen} & Round 2 & 73.1 & 0.600 & 72.4 & 73.8 & 0.03 \\
\rowcolor{weakGreen} & Round 3 & 73.1 & 0.621 & 79.5 & 67.7 & 0.48 \\
\midrule
M5 Trans-8H & Original & 74.0 & 0.604 & 67.9 & 81.4 & -- \\
 & Round 1 & 74.4 & 0.623 & 75.1 & 73.7 & 1.00 \\
 & Round 2 & 74.4 & 0.622 & 75.0 & 73.8 & 1.00 \\
 & Round 3 & 74.4 & 0.611 & 69.5 & 80.1 & 1.00 \\
\midrule
M6 Trans-8H+BERT & Original & 65.1 & 0.469 & 61.0 & 69.9 & -- \\
\rowcolor{sigRed} & Round 1 & 60.8 & 0.478 & 73.6 & 51.9 & 0.007 \\
 & Round 2 & 65.1 & 0.469 & 61.1 & 69.8 & 1.00 \\
\textit{F1 guard failed, Round 3 not applied} & \sout{Round 3} & \sout{65.1} & \sout{0.469} & \sout{61.0} & \sout{69.9} & \sout{1.00}\\
\midrule
M7 Trans-8H+RoBERTa & Original & 68.4 & 0.528 & 67.1 & 69.8 & -- \\
\rowcolor{weakRed} & Round 1 & 66.4 & 0.540 & 76.2 & 58.8 & 0.28 \\
 & Round 2 & 68.4 & 0.529 & 67.2 & 69.8 & 1.00 \\
 & Round 3 & 68.6 & 0.533 & 67.7 & 69.5 & 1.00 \\
\midrule
M8 Trans-16H & Original & 71.8 & 0.579 & 70.8 & 72.8 & -- \\
 & Round 1 & 72.2 & 0.605 & 77.6 & 67.5 & 1.00 \\
\rowcolor{weakGreen} & Round 2 & 72.5 & 0.592 & 72.0 & 73.1 & 1.00 \\
 & Round 3 & 72.1 & 0.593 & 74.1 & 70.2 & 1.00 \\
\midrule
M12 Trans-8H-2E & Original & 74.5 & 0.613 & 69.2 & 80.8 & -- \\
 & Round 1 & 74.6 & 0.623 & 74.2 & 75.1 & 1.00 \\
 & Round 2 & 74.3 & 0.609 & 69.1 & 80.2 & 1.00 \\
 & Round 3 & 75.4 & 0.627 & 71.0 & 80.3 & 1.00 \\
\midrule
M13 Trans-1H-2E & Original & 72.8 & 0.588 & 68.7 & 77.6 & -- \\
 & Round 1 & 73.0 & 0.591 & 69.1 & 77.4 & 1.00 \\
 & Round 2 & 73.5 & 0.599 & 69.7 & 77.8 & 1.00 \\
 & Round 3 & 73.5 & 0.600 & 70.1 & 77.2 & 1.00 \\
\midrule
M14 Hybrid & Original & 76.6 & 0.655 & 77.4 & 75.8 & -- \\
 & Round 1 & 76.7 & 0.656 & 77.1 & 76.3 & 1.00 \\
 & Round 2 & 76.7 & 0.656 & 77.1 & 76.3 & 1.00 \\
 & Round 3 & 76.7 & 0.652 & 74.9 & 78.6 & 1.00 \\
\midrule
M15 CodeBERT & Original & 85.2 & 0.780 & 84.2 & 86.3 & -- \\
 & Round 1 & 85.2 & 0.780 & 84.2 & 86.3 & 1.00 \\
 & Round 2 & 85.2 & 0.783 & 87.2 & 83.2 & 1.00 \\
\textit{Counts not informative, Round 3 not applied} & \sout{Round 3} & \sout{85.2} & \sout{0.780} & \sout{84.2} & \sout{86.3} & \sout{1.00}\\
\bottomrule
\end{tabular}
\end{table}

Figure~\ref{fig:metrics} shows the change of all four metrics. The BERT-based models are clearly more difficult to improve. In M6 and M7, fewer than 0.2\,\% of the tokens have random vectors. CodeBERT starts from pre-trained vectors. Thus little noise is left to remove. The input representation decides whether the edit can help at all.

These results have two weak points. First, rounds 2 and 3 read the same holdout part again. Second, there is only one trained model per architecture, so the effect of the architecture cannot be separated from chance. Section~\ref{sec:controls} tests whether the gains are real. Section~\ref{sec:heads} repeats the edit on 50 new models.

\section{Is the gain real? Control tests}
\label{sec:controls}

Section~\ref{sec:results} shows gains for some models. But any change to the message table can move F1 by chance. This section tests whether the gains come from the repair of the untrained rows, or from any change of the same size. Three controls are run on the eight word-level models, on all 7,608 test patches. The controls test the plain zero edit: only the untrained rows are set to zero, with no bias change and no shrinkage. Thus the F1 changes in this section differ from those of the rounds in Table~\ref{tab:all}.

\begin{figure}[!htbp]
\centering
\includegraphics[width=0.85\linewidth]{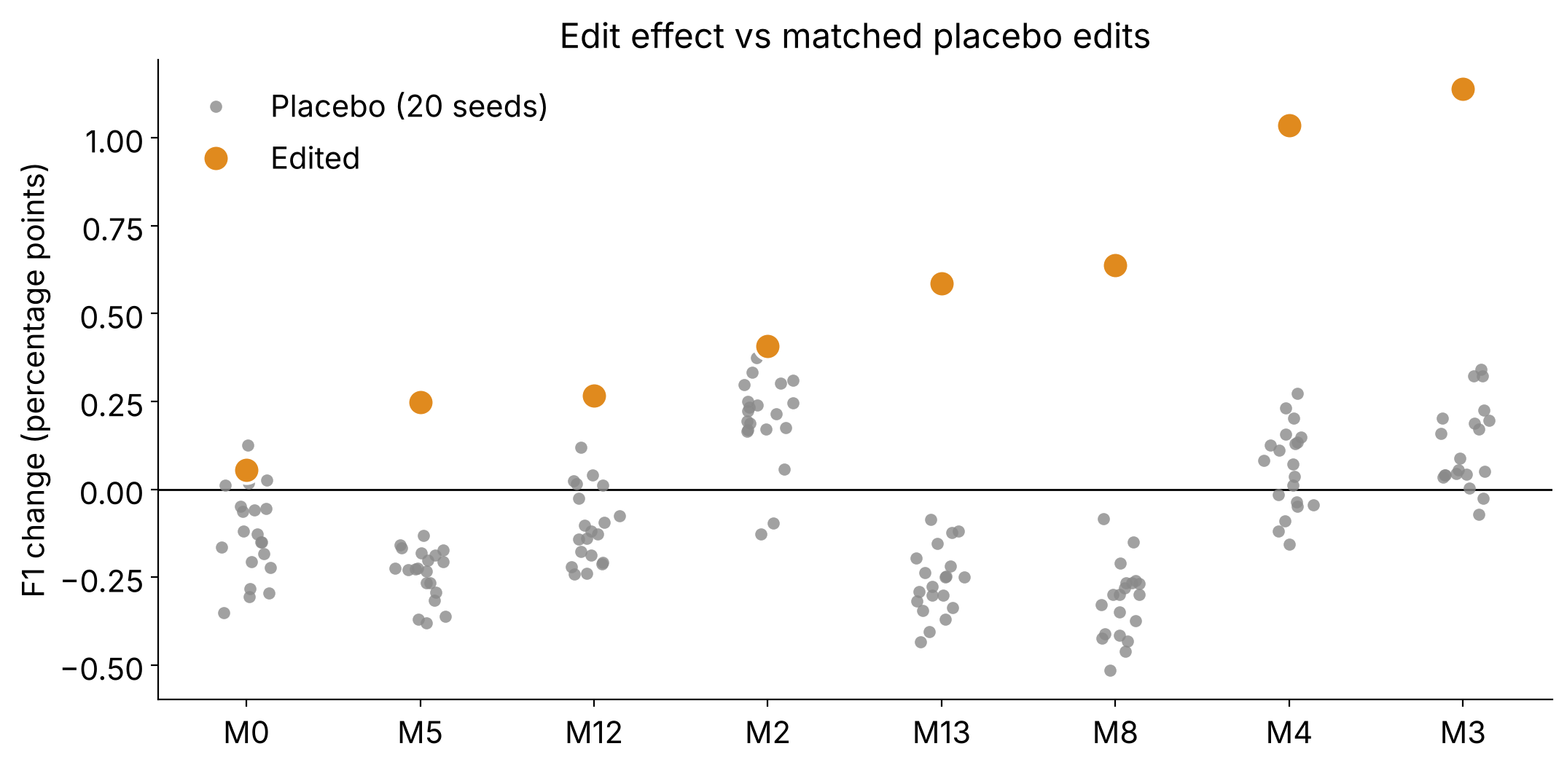}
\caption{F1 change of the real edit (orange) and of 20 placebo edits (grey) for each model.}
\label{fig:placebo}
\end{figure}

\paragraph{Placebo.} The placebo edit sets the same number of rows to zero, but it selects trained rows that occur approximately as frequently in the test messages. This is done 20 times, each time with different random rows (Figure~\ref{fig:placebo}). Table~\ref{tab:ci} gives the F1 change of the real edit, and its difference from the placebo mean, with 95\,\% bootstrap intervals. If an interval does not contain zero, the gain is real. This is true for M3 and M4 in both comparisons. Thus, for these two models, the gain is real, and the placebo does not explain it. The gains of M8 and M13 are probably real, but their intervals almost touch zero. For M0, M2 and M12, no gain is shown.

\begin{table}[!htbp]
\centering
\caption{F1 change of the real zero edit, and of the real edit minus the mean of 20 placebo edits, with 95\,\% confidence intervals (paired bootstrap over patches, 10,000 resamples, 7,608 patches). $p_{\mathrm{Holm}}$ (vs none): the real edit against the original weights; $p_{\mathrm{Holm}}$ (vs placebo): the real edit against the placebo mean. Both are two-sided bootstrap $p$-values after the Holm correction over the 16 tests of this table. Green: both intervals exclude zero; pale green: the lower ends are close to zero.}
\label{tab:ci}
\small
\setlength{\tabcolsep}{4.5pt}
\begin{tabular}{lrrrrr}
\toprule
Model & Real edit [95\,\%] & \shortstack[r]{$p_{\mathrm{Holm}}$\\(vs none)} & \shortstack[r]{Placebo\\mean} & Real $-$ placebo [95\,\%] & \shortstack[r]{$p_{\mathrm{Holm}}$\\(vs placebo)} \\
\midrule
M0 LSTM & $-0.03$ [$-0.72$, $+0.66$] & 1.00 & $-0.56$ & $+0.52$ [$-0.25$, $+1.30$] & 0.96 \\
M2 CNN & $+0.19$ [$-0.47$, $+0.84$] & 1.00 & $+0.02$ & $+0.16$ [$-0.58$, $+0.92$] & 1.00 \\
\rowcolor{sigGreen} M3 Trans-1H & $+1.23$ [$+0.69$, $+1.75$] & 0.002 & $+0.18$ & $+1.05$ [$+0.39$, $+1.70$] & 0.03 \\
\rowcolor{sigGreen} M4 Trans-2H & $+1.41$ [$+0.77$, $+2.04$] & 0.002 & $+0.43$ & $+0.98$ [$+0.26$, $+1.71$] & 0.09 \\
M5 Trans-8H & $+0.24$ [$-0.22$, $+0.69$] & 1.00 & $-0.34$ & $+0.57$ [$+0.01$, $+1.13$] & 0.37 \\
\rowcolor{weakGreen} M8 Trans-16H & $+0.64$ [$+0.10$, $+1.18$] & 0.22 & $-0.28$ & $+0.92$ [$+0.27$, $+1.56$] & 0.07 \\
M12 Trans-8H-2E & $+0.38$ [$-0.16$, $+0.92$] & 0.96 & $-0.17$ & $+0.55$ [$-0.09$, $+1.19$] & 0.63 \\
\rowcolor{weakGreen} M13 Trans-1H-2E & $+0.58$ [$+0.02$, $+1.12$] & 0.37 & $-0.23$ & $+0.81$ [$+0.12$, $+1.52$] & 0.24 \\
\bottomrule
\end{tabular}
\end{table}

\begin{figure}[!htbp]
\centering
\includegraphics[width=0.85\linewidth]{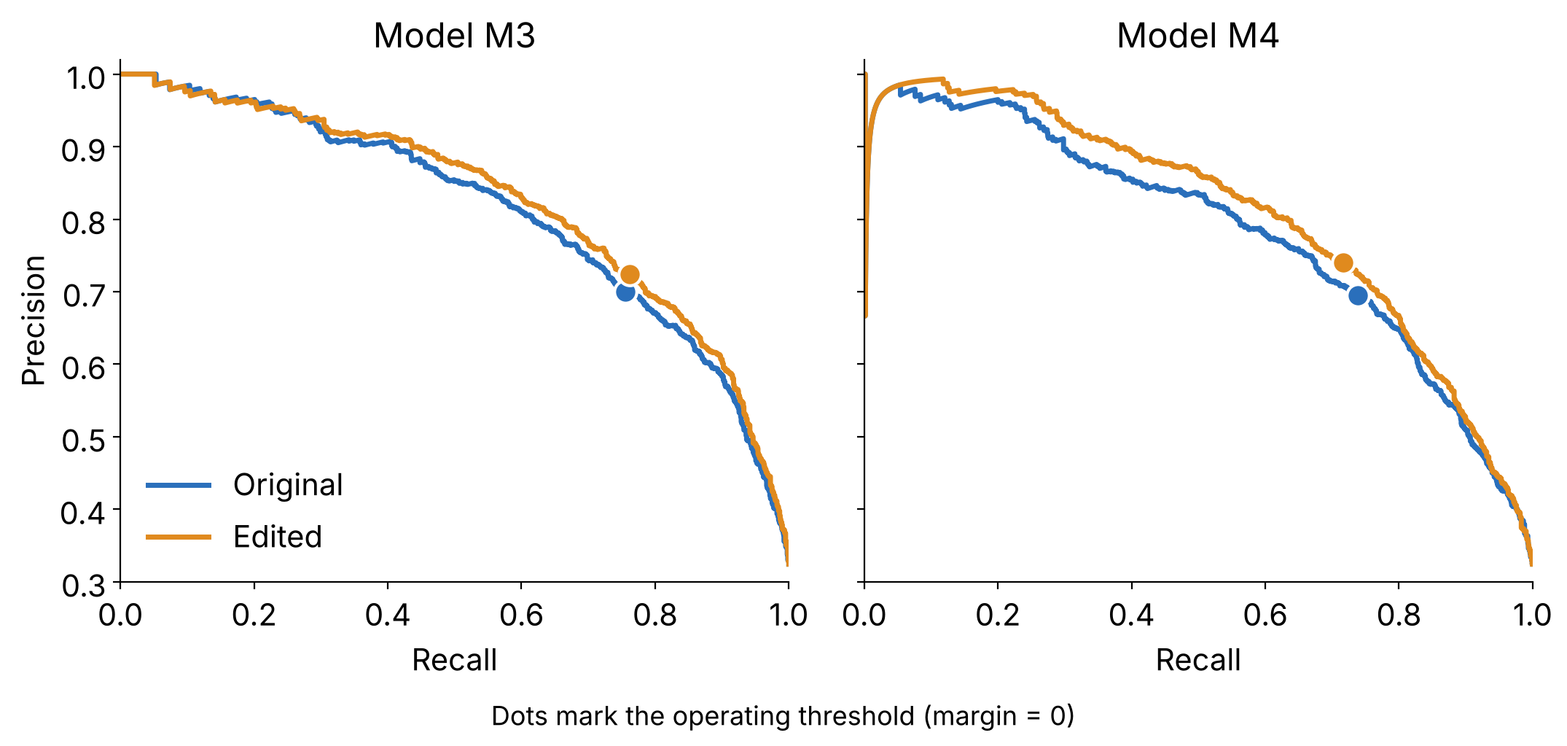}
\caption{Precision-recall curves of M3 and M4 before and after the edit.}
\label{fig:pr}
\end{figure}

\paragraph{Simpler fixes.} A gain can also come from a moved decision threshold only. To test this, two simpler fixes are tried: a move of the decision threshold only, and a least-squares refit of the last layer. These fixes change F1 by $-0.3$ to $+0.3$ points. On M3, M4, M8 and M13, the edit is better than both fixes in 96 to 100\,\% of 50 random data splits. The precision-recall curves show the same result (Figure~\ref{fig:pr}): after the edit, the curves of M3 and M4 are above the original curves at almost every threshold. Thus the gain is not caused only by a moved threshold.

\paragraph{Fill instead of zero.} When the untrained rows are replaced with the mean trained row, F1 is the same as with zero, within 0.05 points (Section~\ref{sec:untrained}).

\paragraph{Limit.} The controls use all 7,608 test patches. These include the patches that the agent used to accept edits. Thus the controls are not a fully independent test.

\subsection{Effect on single predictions}
\begin{figure}[!htbp]
\centering
\includegraphics[width=0.9\linewidth]{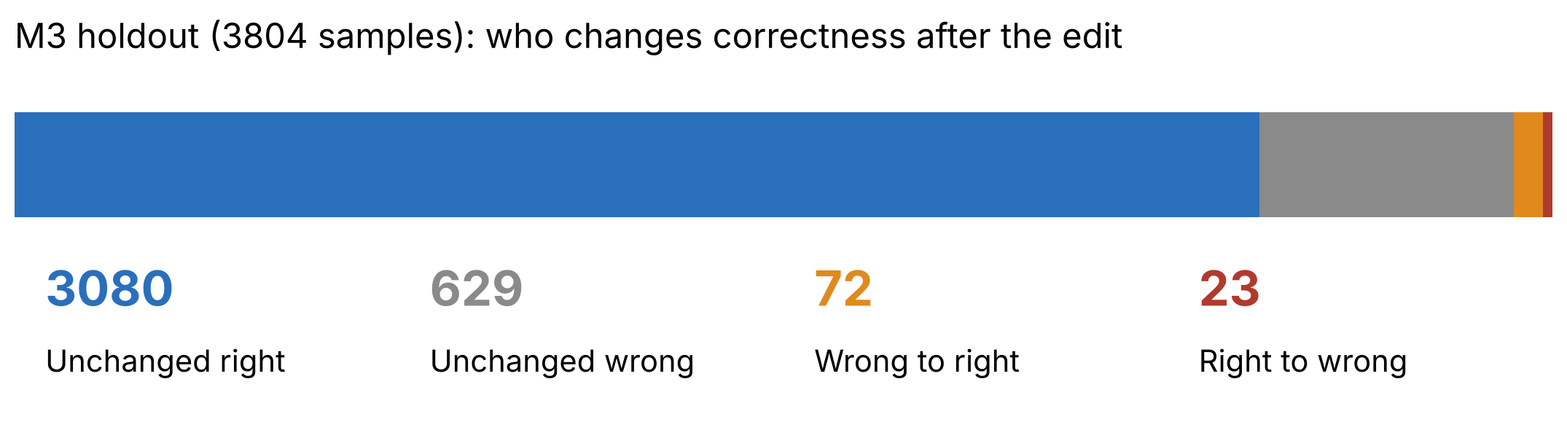}
\caption{M3 holdout: predictions that stay right, stay wrong, get fixed or get broken by the edit.}
\label{fig:flips}
\end{figure}

\begin{figure}[!htbp]
\centering
\includegraphics[width=0.9\linewidth]{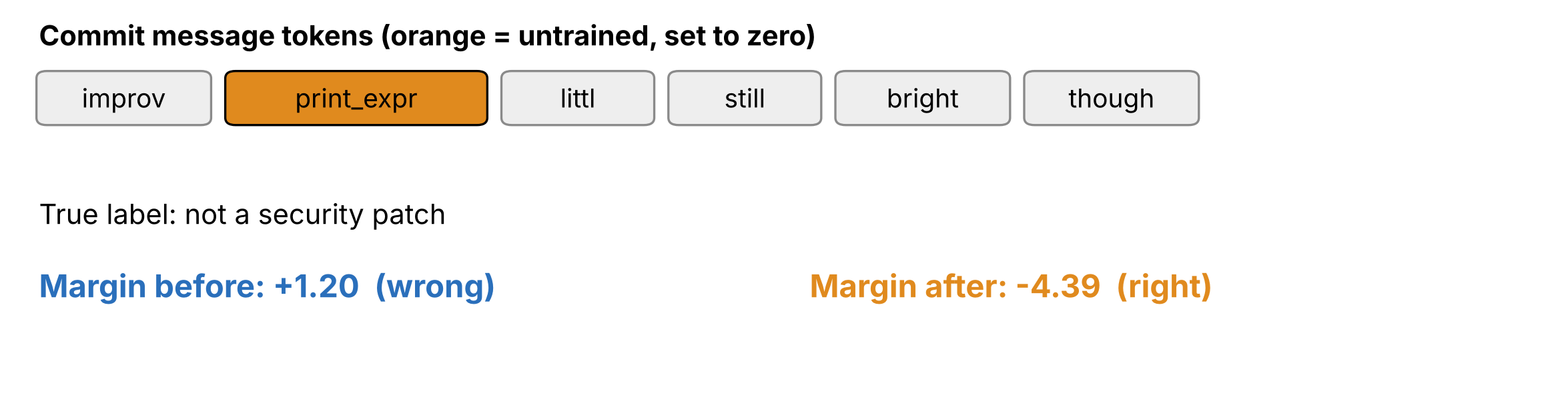}
\caption{A commit message with one untrained token, and its margin before and after the edit.}
\label{fig:example}
\end{figure}

The tests above are statistical. This subsection shows what the edit changes in single predictions. On the M3 holdout, the edit corrects 72 predictions and breaks 23. The other 3,709 predictions do not change (Figure~\ref{fig:flips}). In one corrected case, a commit message has six tokens. One of them (\texttt{print\_expr}) never occurs in training. Its random row pushes the model to the wrong answer (margin $+1.20$). With the row at zero, the margin is $-4.39$, and the answer is correct: not a security patch (Figure~\ref{fig:example}).

Thus the gain is real for M3 and M4. But the defect is the same in all word-level Transformers, and the gain is not. Section~\ref{sec:heads} examines why.

\pagebreak

\section{Why some models gain more}
\label{sec:heads}

All word-level Transformers have the same defect, but a clear gain is found only for M3 and M4. In the six archive Transformers, the link between the gain and the number of heads is weak (rank correlation $-0.71$, $p=0.12$). None of these factors explains the difference: the attention to untrained tokens, the samples near the threshold, the strength of the clean signal, the feed-forward layer and the classifier. With only one trained model per architecture, the effect of the architecture cannot be separated from chance. For example, in M5 the original random values are better than each of 30 new random draws.

\begin{figure}[!htbp]
\centering
\includegraphics[width=\linewidth]{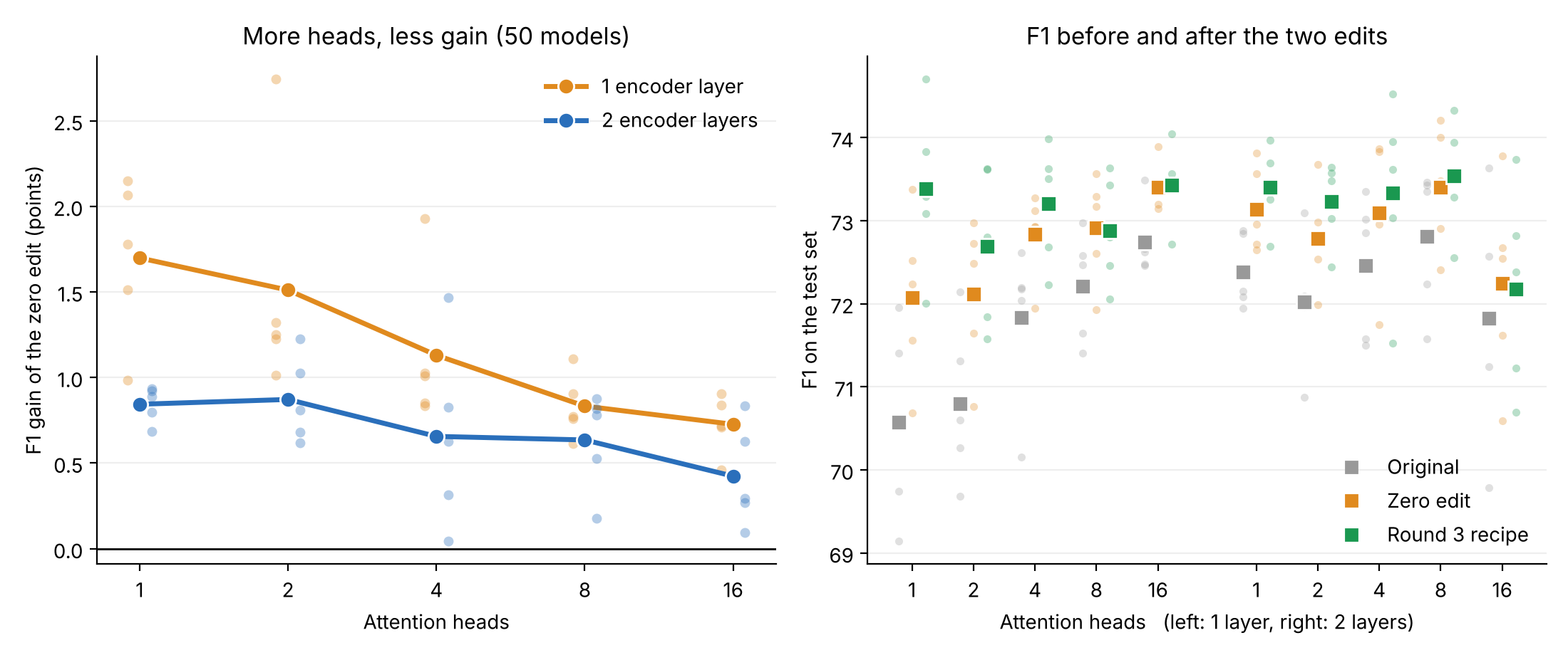}
\caption{F1 gain of the zero edit by number of heads and layers for the 50 new models, and F1 before and after the edits.}
\label{fig:grid}
\end{figure}

\paragraph{50 new models.} Therefore, a full grid of new models is trained. The grid has 1, 2, 4, 8 and 16 heads, each with one and two encoder layers (10 architectures), and five seeds per architecture (50 models). The training uses the recipe of the original notebooks~\cite{skowron2027spi}, with one change: the best epoch is selected on a validation split, not on the test set. The results:
\begin{itemize}
\item The zero edit increases F1 in all 50 models (mean $+0.93$ points, range $+0.04$ to $+2.74$; Figure~\ref{fig:grid}).
\item Each doubling of the heads decreases the gain by 0.18 points. A permutation test checks whether such a decrease can occur by chance. The test uses the ten architecture means. All 14,400 reassignments of the head counts inside each layer group are tried. Only 6 of them give a decrease this steep ($p<0.001$).
\item A second encoder layer decreases the gain by 0.49 points, in all five pairs (sign test $p=0.06$, the lowest value that five pairs can give).
\item The few-head models are also the weakest before the edit, and the edit makes the architectures almost equal. Before the edit, F1 differs between architectures ($p=0.003$). After the edit, the difference is no longer significant ($p=0.09$).
\end{itemize}

\begin{figure}[!htbp]
\centering
\includegraphics[width=\linewidth]{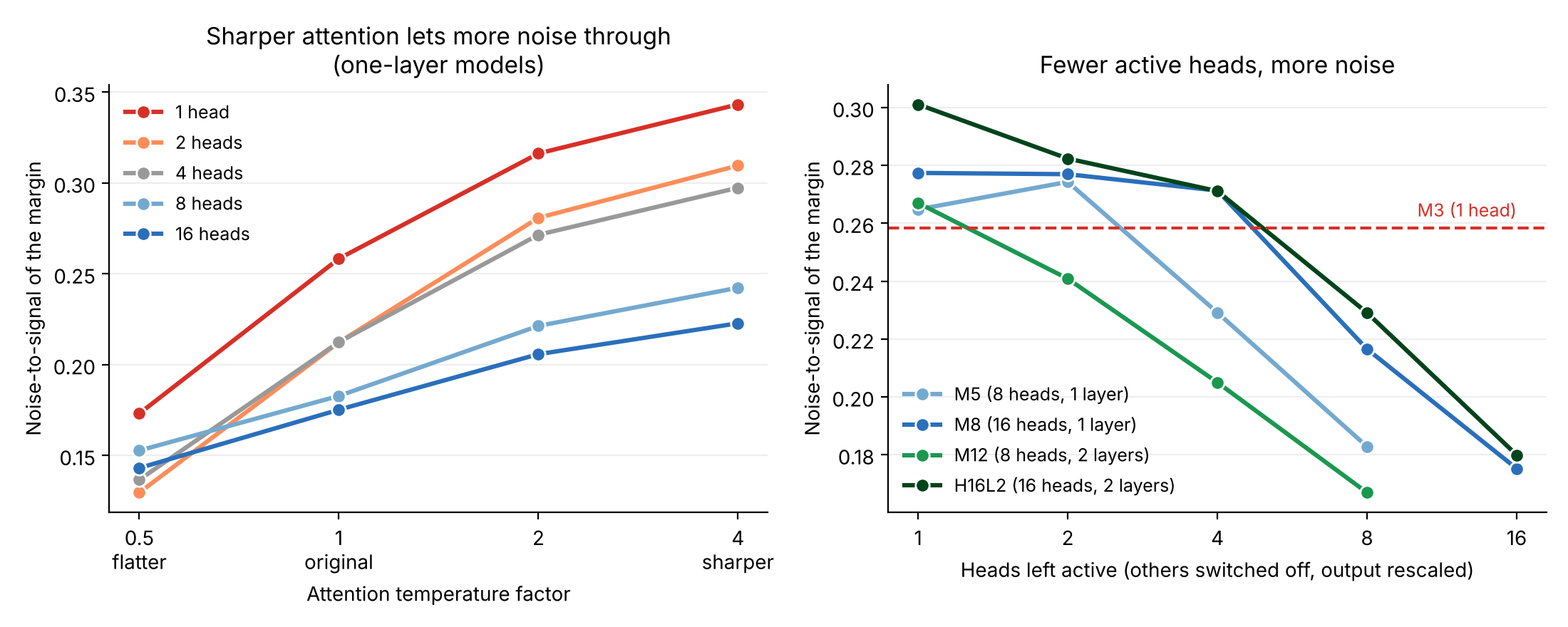}
\caption{Noise-to-signal ratio when the attention is made flatter or sharper, and when heads are switched off.}
\label{fig:mech}
\end{figure}

\paragraph{Mechanism.} The 50 models show that fewer heads give a larger gain. To find out why, the model of Section~\ref{sec:attn} is checked by intervention tests on the same 50 models (Figure~\ref{fig:mech}).
\begin{itemize}
\item The noise travels through the attention weights. The direct path of a random vector explains only approximately 20\,\% of the measured noise. The rest comes from the attention path: the random token changes where the class token looks.
\item Sharper attention gives more noise. When the attention is made flatter, the noise decreases and the architectures become similar. When it is made sharper, the noise increases, most of all in the models with few heads.
\item Fewer active heads give more noise. When heads of the 8-head and 16-head models are switched off, the noise increases to the level of the one-head model.
\end{itemize}
These results agree with the model of Section~\ref{sec:attn}. Each head gets its own random disturbance, and many heads appear to average these disturbances away. With one head, nothing can be averaged. The interventions push the models outside the conditions of training, so F1 decreases. Thus the tests show the direction of the effect, but not its exact magnitude.

\paragraph{Round 3 on the new models.} The tests above use the plain zero edit. Next, the round 3 recipe is tested on the same models. The recipe was selected on the archive models, without the holdout part. It is applied without change to the 50 new models. Against the original weights, the recipe increases F1 by 1.16 points (95\,\% interval 0.94 to 1.40, better in 47 of 50 models). Against the zero edit, it increases F1 by 0.33 points (0.20 to 0.46, better in 40 of 50). The largest extra gain is for the one-head architecture ($+1.3$ over the zero edit, $+2.8$ in total). For 8 and 16 heads with one layer, there is no extra gain. This agrees with the holdout result of the archive M3 ($+2.3$).

\paragraph{Retraining with an UNK token.} A training-free edit is useful only if it competes with a simple retraining. Thus the same 50 models are trained again. This time, every message token that occurs at most once in training is mapped to one shared UNK token. This rule is written before the run. The UNK models are better than the zero edit by 0.40 F1 points (95\,\% interval 0.16 to 0.63, 35 of 50 pairs, sign test $p=0.007$). But they are not better than the round 3 recipe: the difference is $+0.07$ ($-0.20$ to $+0.35$, 26 against 24). Thus a recipe without training gives approximately the same F1 as retraining. For the one-head architecture, the recipe is better (73.4 against 72.1). For 16 heads and two layers, UNK is better (73.1 against 72.2). But this trend over the head count is not significant ($p=0.12$).

\paragraph{Cost.} The 50 UNK runs take 8.7 hours on one RTX 4090 GPU (624 seconds per model). The round 3 edit multiplies each row of the embedding table by one factor. This takes approximately 10 milliseconds on a CPU, plus one count of the tokens in the training set.

\paragraph{Limit.} The gains on the new models are measured on all 7,608 test patches, without a guard step. Also, the new models are a little weaker than the archive models, which were the result of extensive tuning.

\section{Cases that an edit cannot repair}
\label{sec:limits}

Sections~\ref{sec:results} to~\ref{sec:heads} show where the edit helps. This section shows where it does not help, and why.

\subsection{Can M6 and M7 be repaired without training?}
\label{sec:m6m7}
No. One possible explanation of their failure is input text without word borders. This explanation is correct for M7 and for the messages of M6, but not for the code input of M6. When normally split text is given, both models become worse (M6 from 65.1 to 58.3, M7 from 68.4 to 37.4). The reason: the models learned the glued format. When trained rows are copied into their untrained twins, approximately half of the M7 loss is recovered, but the result is still 13.5 points below the original. No change without training is better than the original. Thus these models must be retrained.

\subsection{Why most errors stay}
\label{sec:hardcore}
The eight word-level models share a hard core of errors: 142 of the 3,804 holdout patches are wrong in all of them. Thirty of these patches are read by hand. They include silent security fixes with a neutral message, ordinary fixes with security words, empty messages and label errors. Two patches with the label non-security fix public CVEs. The models decide mainly from the commit message. Of the security patches whose message contains no security word, 36 to 51\,\% are missed. The data and the training setup cause these errors. A weight edit can repair a defect with a known cause. But an edit cannot add information that the representation does not hold.

\section{Discussion}

\paragraph{Representation quality sets the limit of an edit.} The twelve models show a clear gradient. Word-level tables that are trained from zero contain random rows. The gain of these models from an edit grows with how much of this noise reaches the decision. Sub-word inputs (M6, M7) have almost no unseen units, and pre-trained vectors (M15) have none. Thus the same edit has nothing to remove. Part of the quality gap between representations is not caused by the classifier. It is caused by the untrained part of the representation, and it can be measured and removed after training. The architecture that reads the representation sets the size of this gap. Attention with few heads makes it larger, and many heads appear to average it away. A study with a larger sample is needed to verify this claim, though.

\paragraph{What the LLM agent adds.} The agent finds the defects and the rules alone, from the raw weights and the data, without a hint: the untrained rows, the class-weight constant in the output bias, unused code branches and dead LSTM states (Table~\ref{tab:defects}). The agent also makes one wrong step: the bias correction of round 1 increases accuracy, but F1 decreases. The guard rule makes this visible. The useful result of the agent sessions is a defect with a known cause and a simple, fixed recipe that a person can check. This is different from knowledge editing~\cite{meng2022rome,meng2023memit,yao2023editing}, where the edit target is given. Here, the agent must find the target. The result agrees with weight-space programming~\cite{takehi2026wsp} on two points:
\begin{itemize}
\item an LLM can diagnose a network from its weights and write a repair;
\item an edit can remove a fault that hides an ability, but it cannot add an ability that is missing.
\end{itemize}
M6 and M7 (Section~\ref{sec:m6m7}) and the hard core of errors (Section~\ref{sec:hardcore}) show the same behaviour.

\paragraph{Training-free repair as an alternative to retraining.} On 50 models, the round 3 recipe gives the same F1 as retraining with an UNK token, at a small fraction of the cost (Section~\ref{sec:heads}). Thus a cheap check is available for any word-level model whose vocabulary is built on more data than the training set: count the training occurrences of each token, and shrink the rows by this count. Through the usage of the Scalpel, rules like this can be found and easily verified for any other use case of those sorts.

\section{Limitations}
The study has these limitations:
\begin{itemize}
\item All rounds read the same holdout part again. The 50 new models (Sections~\ref{sec:method} and~\ref{sec:heads}) added as part of control tests are an independent check, but their gains are measured without a guard step.
\item The guard metric is changed by the authors after round 1, from MCC to F1.
\item Twelve models and three rounds give 36 comparisons. After the Holm correction, four stay significant.
\item The control tests use all 7,608 test patches, including the patches that the agent used to accept edits. Thus they are not a fully independent test.
\item Only one dataset (PatchDB) and one agent (Claude Fable 5.2) are used.
\item The gains are small in absolute terms: at most 2.3 F1 points on the archive models, and approximately 1 point on average on the new models. However, the starting point here is much higher (all models scored 65--85\,\% F1-score even before the edits~\cite{skowron2027spi}) than in the use cases of the original work~\cite{takehi2026wsp}. There, the edited models had severe, known defects. They included Qwen3.5-0.8B, which scored barely 7.9\,\% on MATH-500 because of reasoning loops described in its model card, and a driving policy that never reached its goal. Such a defect and such an initial result leave much room for a gain. The models targeted here with WSP through Scalpel were previously trained and tuned for the task at hand~\cite{skowron2027spi,wang2021patchrnn} and had less room for further improvements.
\end{itemize}

\pagebreak
\section{Conclusions}
This study applies weight-space programming to the input representation of security-patch classifiers. The method improves some of the models without retraining, but not all of them. Table~\ref{tab:verdict} gives the results for each group of models. The main findings are:
\begin{itemize}
\item In word-level embedding tables, untrained rows keep their random start values and add noise to the decision. This noise is removed without training when these rows are set to zero, or when every row is shrunk by $c/(c+3)$.
\item On the archive models, the gain is real for the one-head and two-head Transformers (M3 $+2.3$ F1, significant after a Holm correction over 36 tests; M4 $+1.5$). Models with sub-word or pre-trained representations do not gain.
\item On 50 new models, the edit increases F1 in every model (mean $+0.93$, $+1.16$ with the round 3 recipe). Each doubling of the attention heads decreases the gain by 0.18 points. The intervention tests suggest that the noise travels through the attention weights and that many heads average it away. A larger sample should verify this mechanism.
\item A fixed training-free recipe gives approximately the same F1 as retraining with an UNK token, in milliseconds instead of minutes per model.
\item An LLM agent with a tool interface and a guard rule can find such representation defects and invent the repair rules alone, from the raw weights. The guard rule is necessary because one of the plausible edits of the agent (the bias correction) decreased F1, and this could have been missed without the automated guard step provided by Scalpel.
\end{itemize}

\begin{table}[!htbp]
\centering
\caption{Result for each group of models, summarising Sections~\ref{sec:results} and~\ref{sec:heads}.}
\label{tab:verdict}
\small
\begin{tabularx}{\linewidth}{l>{\raggedright\arraybackslash}p{3.2cm}l>{\raggedright\arraybackslash}X}
\toprule
Models & F1 change (rounds 2 and 3) & Applied & Reason \\
\midrule
M3, M4 & M3 $+1.8$, $+2.3$; M4 $+1.5$, $+1.5$ & yes & 18\,\% of message words have random vectors; zero removes the noise. \\
M5, M8, M12, M13 & $-0.3$ to $+0.9$ (noise level) & yes & Same defect, but less of the noise reaches the decision. \\
M0, M2 & 0 to $+1.0$ (noise level) & partly & Little random noise; the LSTM defect needs retraining. \\
M6, M7 & 0 to $+0.2$ & no & Under 0.2\,\% of tokens have random vectors; the defect is the learned input format (Section~\ref{sec:m6m7}). \\
M14, M15 & $-0.1$ to $+0.1$ & no & No such defect; CodeBERT starts from pre-trained vectors. \\
\bottomrule
\end{tabularx}
\end{table}

All the observations and conclusions obtained via this research are a fresh contribution to the research area of weight-space programming. The authors remain committed to extending the research on WSP in the future on other datasets, with other agents, and on models with sub-word representations, where different defects can be found.

\pagebreak
\section*{Code and data availability}
The tool, the session journals, the control tests, the 50-model experiments and round 3 are available in the GitHub repository \texttt{scalpel-weight-editing-for-patchrnn}. The archive models and notebooks come from the previous work by the authors of this article~\cite{skowron2027spi}; the data is PatchDB~\cite{wang2021patchdb}.

\section*{CRediT authorship contribution statement}
\textbf{Adam Mastalerz:} Conceptualisation, Methodology, Software, Formal analysis, Investigation, Data curation, Visualisation, Writing -- original draft.
\textbf{Tomasz Skowron:} Resources, Writing -- review \& editing.
\textbf{Arkadiusz Czerwi\'nski:}  Validation, Writing -- review \& editing.
\textbf{Adam Doma\'nski:}  Writing -- review \& editing.
\textbf{Jakub Szygu{\l}a:} Writing -- review \& editing.

\section*{Declaration of competing interest}
The authors declare that they have no known competing financial interests or personal relationships that could have appeared to influence the work reported in this paper.

\section*{Declaration of generative AI and AI-assisted technologies in the manuscript preparation process}
During the preparation of this work, the authors used Claude (Anthropic) for readability revisions of the manuscript, and the use of LLM agents is the object and method of the study (\texttt{claude-fable-5-2} and \texttt{claude-sonnet-5-5}) as described in Section~\ref{sec:tool}. After using this tool, the authors reviewed and edited the content as needed and take full responsibility for the content of the published article.

\section*{Funding}
This research did not receive any specific grant from funding agencies in the public, commercial, or not-for-profit sectors.

\bibliographystyle{unsrtnat}
\bibliography{references}

\end{document}